\documentclass[]{fairmeta}

\usepackage{amsmath,amssymb}
\usepackage{colortbl}
\usepackage{xspace}

\newcommand{\method}{Fuxi\xspace}
\newcommand{\roleres}{RQ-Res\xspace}
\newcommand{\rpmoe}{RP-MoE\xspace}
\newcommand{\uvae}{End-to-End Unified VAE\xspace}
\newcommand{\understand}{\mathsf{U}}
\newcommand{\generate}{\mathsf{G}}

\newcommand{\norm}[1]{\left\lVert #1 \right\rVert}

\usepackage{xcolor}

\definecolor{fuxiF}{HTML}{6759C8}
\definecolor{fuxiu}{HTML}{2C869B}
\definecolor{fuxix}{HTML}{467E85}
\definecolor{fuxii}{HTML}{B54284}

\newcommand{\FuxiGrad}{%
  \textcolor{fuxiF}{F}%
  \textcolor{fuxiu}{u}%
  \textcolor{fuxix}{x}%
  \textcolor{fuxii}{i}%
}

\title{\texorpdfstring{\FuxiGrad: Conflict-Aware Tri-Level Coordination for Unified Multimodal Understanding and Generation}{Fuxi: Conflict-Aware Tri-Level Coordination for Unified Multimodal Understanding and Generation}}

\author[1]{Yatai~Ji}
\author[2]{Shanlin~Sun}
\author[2]{Tian~Xie}
\author[2]{Shoufa~Chen}
\author[2]{Tan~Wang}
\author[2]{Dake~Chen}
\author[2]{Mengmeng~Xu}
\author[3]{\newline Zixuan~Ye}
\author[1]{Yuanpeng~Tu}
\author[1]{Zhiheng~Liu}
\author[1]{Shilong~Zhang}
\author[2]{Wenyi~Wu}
\author[2]{Feng~Cai}
\author[2]{Belinda~Zeng}
\author[1,\dagger]{\newline Ping~Luo}
\author[2,\dagger]{Zhe~Wang}

\affiliation[1]{The University of Hong Kong}
\affiliation[2]{Meta}
\affiliation[3]{The Hong Kong University of Science and Technology}

\contribution[\dagger]{Corresponding authors}

\abstract{Unified multimodal models aim to understand, generate, and edit visual content within a single network, so that the same visual knowledge can support perception, reasoning, and synthesis. In practice, however, understanding and generation place different demands on a shared backbone: understanding emphasizes high-level semantics, whereas generation requires fine-grained spatial detail. In our gradient analysis, the two tasks show little conflict in their optimization directions, as their gradients remain nearly orthogonal. The conflict lies instead in their competing demands on the shared network: the two tasks prefer different depths and compete for the same feed-forward capacity. Based on these observations, we present \textbf{\method}, a unified model that coordinates the two tasks at three levels, keeping a shared backbone while giving understanding and generation tokens their own pathways. At the depth level, \emph{Role-Queried Attention Residuals} let understanding and generation tokens adaptively fuse features from different depths for their respective functions. At the width level, \emph{Role-Pooled Mixture-of-Experts} provide separate understanding and generation expert pools to allocate capacity to each task. At the representation level, an \emph{End-to-End Unified VAE} trains the autoencoder inside the model, so that a single latent space shaped by understanding and reconstruction serves every task. With one backbone and shared visual representations, \method handles image understanding, generation, and editing; each of the three modules improves both understanding and generation, and the full model achieves strong performance across a wide range of understanding and generation benchmarks.
}

\correspondence{Ping Luo at \href{mailto:pluo.lhi@gmail.com}{pluo.lhi@gmail.com}; Zhe Wang at \href{mailto:allenzhewang@meta.com}{allenzhewang@meta.com}}

\metadata[Code]{\url{https://github.com/facebookresearch/fuxi}}
\metadata[Project page]{\url{https://fuxi-umm.github.io}}

\begin{document}

\maketitle

\begin{figure}[p]
    \centering
    \includegraphics[width=\textwidth]{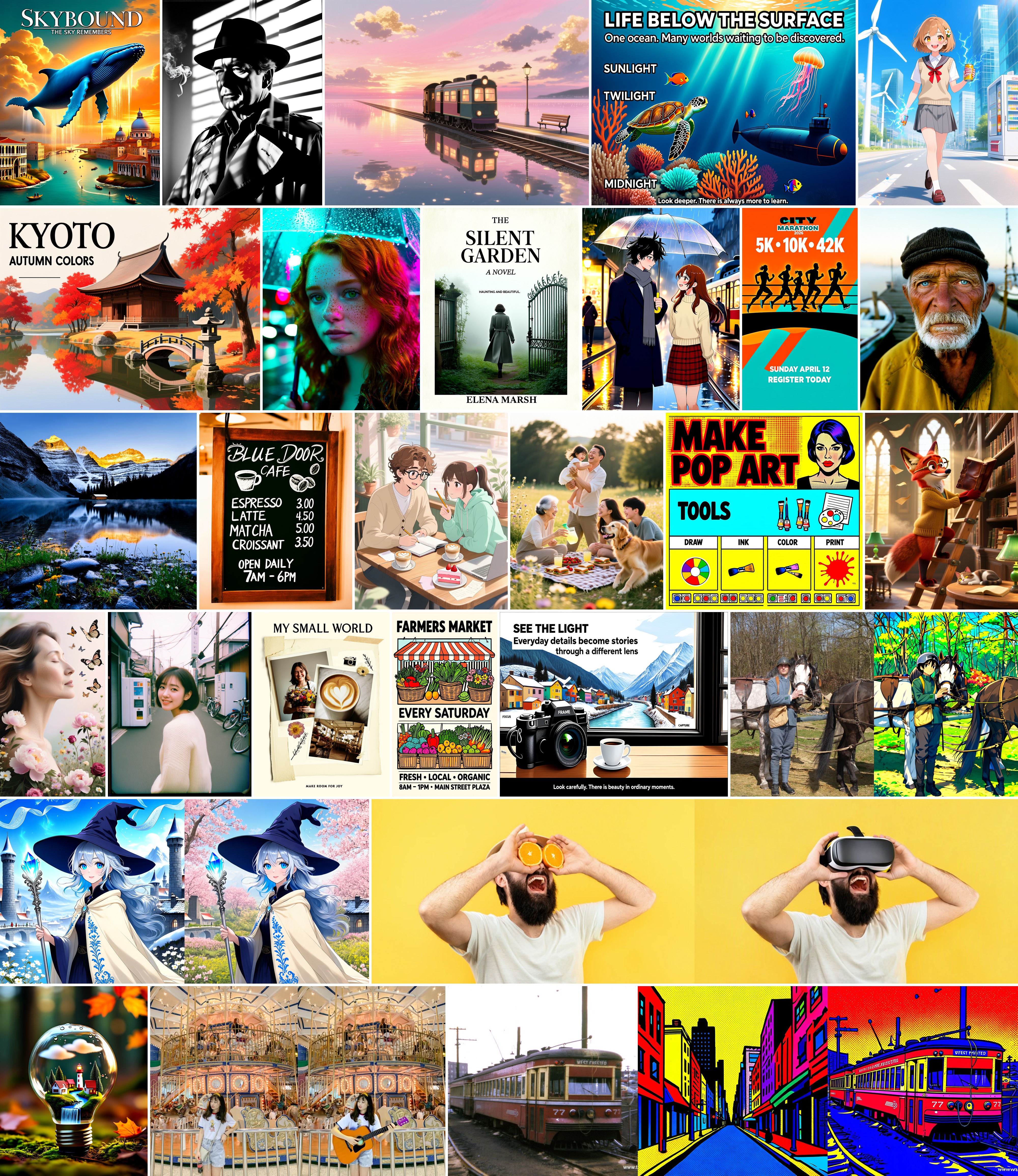}
    \caption{\textbf{\method performs high-quality text-to-image generation and image editing.} The generated images cover photorealistic portraits, posters with rendered text, anime-style illustrations, and landscapes. The editing examples include style transfer, background replacement, object replacement and addition, and editing with multiple reference images.}
    \label{fig:teaser}
\end{figure}

\section{Introduction}
\label{sec:intro}

\begin{figure*}[t]
  \centering
  \includegraphics[width=\linewidth]{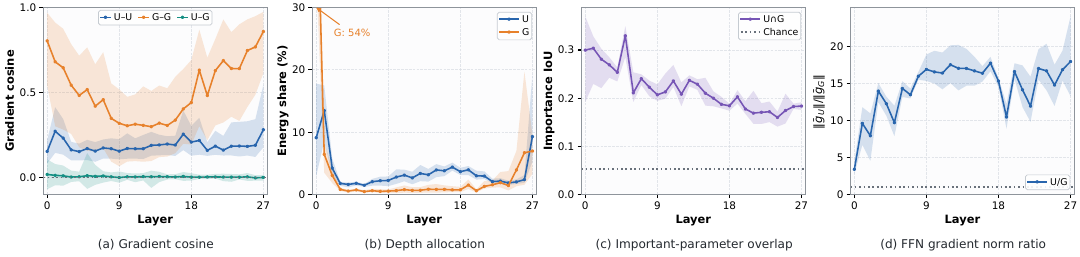}
  \caption{
  \textbf{Where the conflict between understanding ($\understand$) and generation ($\generate$) lies.}
  Gradient probes on a dense unified model during pretraining (Appendix~\ref{app:gradient-analysis}); lines show the mean over checkpoints and shading their range.
  (a)~Gradients of the same task point in similar directions, whereas cross-task gradients are nearly orthogonal: individual pairs are at times slightly negative, but never strongly opposed.
  (b)~$\generate$ concentrates its gradient energy in input-adjacent layers, whereas $\understand$ spreads it across depth, motivating role-specific depth retrieval (Sec.~\ref{sec:roleres}).
  (c)~The most important parameters of the two tasks (the top 10\% by squared gradient) overlap well above chance, (d)~and the $\understand$ loss produces much larger FFN gradients than the $\generate$ loss, motivating role-specific expert capacity (Sec.~\ref{sec:rpmoe}).}
  \label{fig:joint_motivation}
\vspace{-0.3cm}
\end{figure*}

Unified multimodal models (UMMs) aim to understand and generate visual content with a single network \citep{chameleon,emu3,transfusion,showo,janus,bagel,tuna}. The promise goes beyond a simpler interface: knowledge acquired for recognition \citep{siglip2,llava,mapvlp,scl} and reasoning \citep{cot,mmcot,deepseekr1,spatialdualpath,refinevlm} should inform synthesis \citep{metaquery,bagel,kang2026transfer,promptavideo}, and learning to synthesize should sharpen perception \citep{harmon,diva,symbioticmoe}. Realizing this promise is difficult because the two tasks ask different things of a shared network. Understanding is trained with next-token cross-entropy and favors abstract, discriminative features; generation is trained with denoising or flow matching and must retain dense spatial detail.

Existing UMMs differ in how much of the network the two tasks share. Some connect a multimodal LLM \citep{qwen25vl,idavlm} to an external diffusion generator \citep{metaquery,blip3o} or give understanding and generation separate visual encoders \citep{janus,januspro}. Autoregressive models discretize images into tokens and predict text and visual tokens with one Transformer \citep{chameleon,emu3,liquid,showo}. Mixture-of-Transformers (MoT) models share self-attention over the whole sequence but give each task its own Transformer weights \citep{mot,lmfusion,bagel,sensenovau15}, so the two tasks are handled largely by separate modules joined through attention. A further family learns both tasks in a single backbone on one continuous visual representation \citep{showo2,harmon,tuna}: a VAE encodes each image into a latent, a visual encoder stacked on this latent produces the visual tokens that understanding reads, and a flow head generates images in the same latent space. We build on this family because it is the most unified: the two tasks share both the backbone and the visual representation.

Several studies have analyzed how the two tasks interfere in a unified model. Gradients of different tasks or modalities conflict to a degree that varies with depth \citep{unix,beyondlayers}, and the tasks develop different internal representations and attention patterns \citep{unifork,diva,aia}; such findings have motivated separating the tasks or modalities at certain layers \citep{unix,unifork}. It remains unclear whether the same holds when both the backbone and the visual representation are shared. We therefore analyze how the two tasks interact in such a model by measuring the gradients of their losses layer by layer during training (Fig.~\ref{fig:joint_motivation}; details in Appendix~\ref{app:gradient-analysis}).

We first use gradient directions to check whether the two tasks conflict in optimization. As shown in Fig.~\ref{fig:joint_motivation}a, the gradients of understanding and generation are nearly orthogonal at every layer, with no clear opposition, whereas gradients from different batches of the same task point in similar directions. An update for one task thus barely undoes the progress of the other, which supports learning both with a single set of backbone parameters. The difficulty lies instead in how they use the shared network. In depth, the two tasks distribute their learning across layers very differently: generation concentrates its gradient energy in the input-adjacent layers, whereas understanding spreads it across depth (Fig.~\ref{fig:joint_motivation}b). The two tasks thus favor features from different depths, yet in a standard residual stream every layer receives the same fixed sum of all earlier layers, whichever task it serves. In width, the most important parameters of the two tasks (the top 10\% by squared gradient) overlap substantially (Fig.~\ref{fig:joint_motivation}c), and understanding dominates the gradients that the feed-forward layers receive (Fig.~\ref{fig:joint_motivation}d), so generation must learn its features in capacity shaped mostly by the other task. A further gap lies in the visual representation. The VAE latent is trained only for reconstruction, and existing models keep the VAE frozen \citep{showo2,bagel,tuna}. This non-end-to-end design limits understanding: visual information that the VAE discards, or encodes in a form ill-suited to semantics, cannot be recovered by any layer above.

\begin{figure*}[t]
\centering
\includegraphics[width=\linewidth]{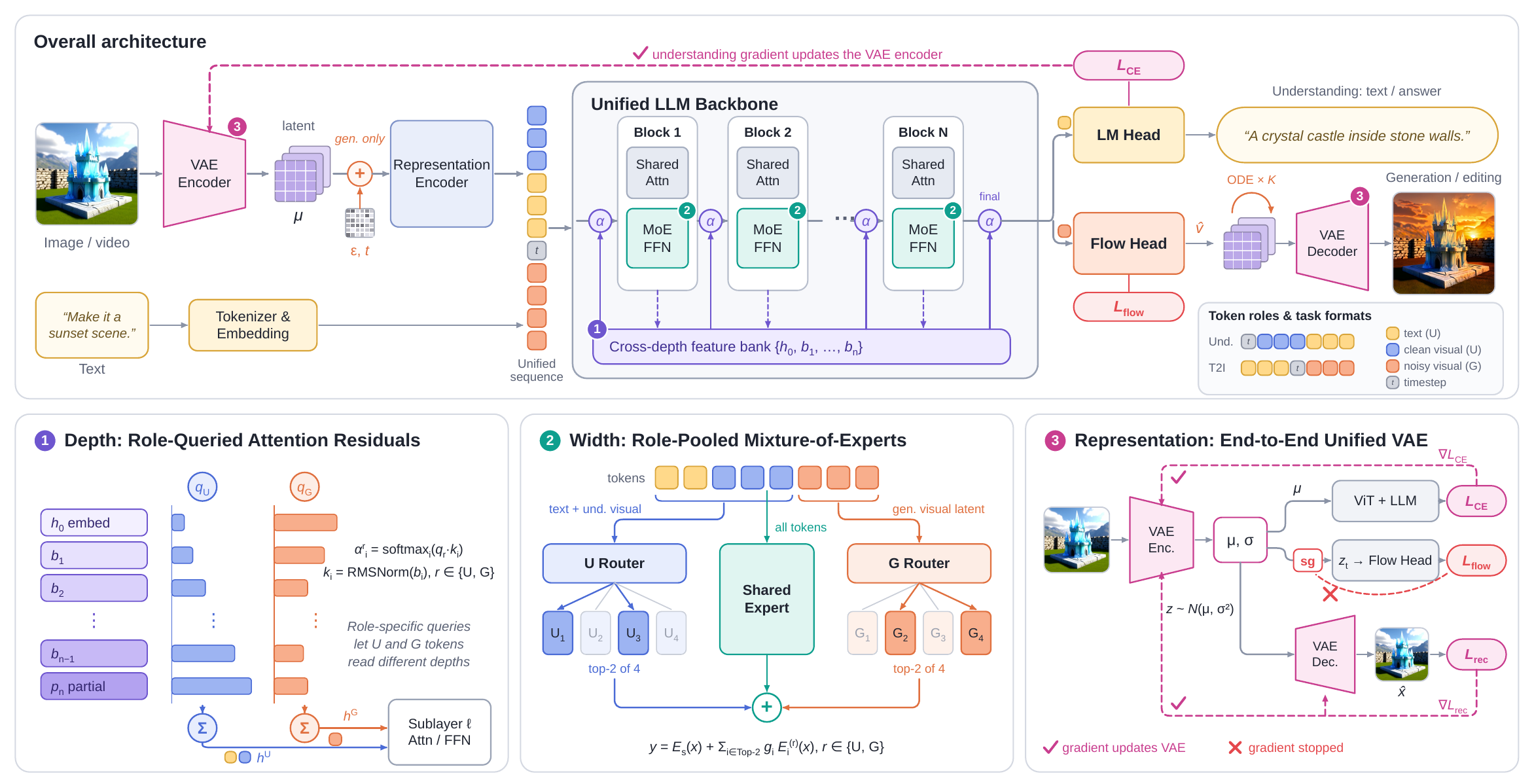}
\caption{
\textbf{Overview of \method.} All tokens share one sequence and one backbone, and each token carries an understanding ($\understand$) or generation ($\generate$) role.
An LM head predicts text and a flow head predicts velocity.
(1)~\emph{Role-Queried Attention Residuals}: before every sublayer, $\understand$ and $\generate$ tokens retrieve their inputs from the same residual history with role-specific queries.
(2)~\emph{Role-Pooled MoE}: every feed-forward layer combines an always-active shared expert with separate $\understand$ and $\generate$ expert pools.
(3)~\emph{\uvae}: the VAE is trained inside the model by the understanding and reconstruction losses, while the flow loss is stopped at the latent.}
\label{fig:fuxi_architecture}%
\end{figure*}

These observations call for coordination rather than separation: keep one shared backbone, but give each task what it needs at the level where the two differ. We introduce \textbf{\method} (Fig.~\ref{fig:fuxi_architecture}), a conflict-aware unified model built on this principle. Every token takes an understanding or a generation role determined by the data format: the visual tokens of a generation sample take the generation role, and all other tokens---including the prompt of a text-to-image sample---take the understanding role. At the \textbf{depth} level, \emph{Role-Queried Attention Residuals} (RQ-Res) build on Attention Residuals \citep{attentionresiduals} and let each layer adaptively fuse features from all earlier depths, with separate fusion weights for understanding and generation tokens, so that each task draws on the depths it needs. At the \textbf{width} level, \emph{Role-Pooled Mixture-of-Experts} (RP-MoE) add separate understanding and generation expert pools to the feed-forward layers, so that each task learns its own knowledge in dedicated experts and the two compete less for the same capacity. At the \textbf{representation} level, an \emph{End-to-End Unified VAE} trains the VAE inside the unified model with the understanding and reconstruction losses, so that the VAE latent receives semantic supervision and learns to extract the visual information needed for understanding. Together, these components let a single model with one shared visual representation handle image understanding, generation, and editing, while each task obtains the depth, capacity, and representation it needs.

In controlled experiments that start from a common dense model, each component improves both understanding and generation, and combining all three gives the best results. The full model achieves strong performance on a wide range of image understanding, generation, and editing benchmarks. Our contributions are threefold:
\begin{itemize}
  \item We analyze how understanding and generation are optimized in the shared backbone of a UMM with a unified visual representation. Cross-task gradients are nearly orthogonal, which supports a single shared backbone, but the two tasks differ in how they use network depth and feed-forward capacity, and both rely on a VAE latent trained only for reconstruction.
  \item Guided by this analysis, we propose three coordination mechanisms: Role-Queried Attention Residuals, which let each role adaptively fuse features across depth; Role-Pooled MoE, which allocates separate expert capacity to the two roles; and an End-to-End Unified VAE, which learns the shared visual latent jointly with the unified model.
  \item We build \method, a unified model that integrates the three mechanisms in one backbone with one shared visual representation. Each mechanism improves both understanding and generation in controlled ablations, and \method achieves strong performance across image understanding, generation, and editing benchmarks. We further extend \method to video, where it also achieves strong video understanding and generation performance.
\end{itemize}

\section{Related Work}
\label{sec:related}

\paragraph{Unified multimodal models.} Existing UMMs differ mainly in where they separate understanding from generation. \emph{Bridged} systems connect a multimodal LLM to a separate diffusion generator through learnable queries or semantic features \citep{metaquery,blip3o,uniworld,omnigen2}, sharing knowledge but little capacity \citep{kang2026transfer}. \emph{Fully shared} models train one Transformer on both objectives, over discrete visual tokens with autoregressive \citep{chameleon,emu3,liquid} or masked prediction \citep{showo}, over continuous latents with diffusion or flow heads \citep{transfusion,showo2,harmon,tuna}, with decoupled visual encoders \citep{janus,januspro,janusflow}, or directly on pixels \citep{tuna2}. \emph{Partitioned} models share the sequence but split weights: in every layer by modality or task as in Mixture-of-Transformers \citep{mot,lmfusion,bagel,sensenovau15,pixelumm}, in task-specific experts \citep{unidecouple}, or at fixed depths \citep{unifork,unix}. Studies of how the two tasks interact report gradient conflict in discrete-token models \citep{unix,beyondlayers}, depth-dependent alignment between modalities \citep{unifork}, and divergent task representations \citep{diva,aia}, whereas a controlled audit finds that directional conflict metrics poorly predict the understanding--generation trade-off \citep{conflictaudit}. Classic multi-task remedies rebalance losses or remove conflicting gradient components \citep{gradnorm,pcgrad,cagrad}. In a continuous-latent UMM, our gradient analysis finds instead that cross-task gradients are nearly orthogonal and that the tension lies in how depth, feed-forward capacity, and the visual latent are shared, which we address within one backbone rather than by separating the two tasks.

\paragraph{Cross-layer aggregation.} Dense connectivity \citep{densenet}, depth-weighted averaging \citep{denseformer}, and hyper-connections \citep{hyperconn,muddformer,chimera} let later layers reuse earlier representations. Attention Residuals \citep{attentionresiduals} replace the residual sum with a softmax retrieval over the depth history, and the block variant has been adopted in large language and video generation models \citep{kimik3,sanavideo2}. Features serving different purposes are known to reside at different depths \citep{elmo,perceptionencoder,repa}, and in UMMs routers have been used to skip layers or select hidden states \citep{unimod,mos}. To our knowledge, existing Attention Residual variants apply the same queries to every token, including those with several queries per readout \citep{msar} and those that mix clean conditioning tokens with noisy flow tokens \citep{reactvla}. RQ-Res selects the query by token role, so understanding and generation compose different depth mixtures within one network: generation tokens can keep drawing on shallow features, while understanding tokens can favor deeper ones.

\paragraph{Mixture-of-experts.} MoE layers increase model capacity while activating only a few experts per token \citep{shazeer2017moe,gshard,switchtransformer}. Shared experts \citep{deepseekmoe}, auxiliary-loss-free load balancing \citep{lossfree2024,deepseekv3}, and upcycling from dense models \citep{upcycling} are now common, and shared and task-specific experts were first combined in multi-task learning by MMoE and PLE \citep{mmoe,ple}. Multimodal models group experts by modality \citep{vlmo,moma,onecat}, make gating task-aware \citep{unidecouple,tagmoe}, or dedicate separate streams or expert groups to understanding and generation \citep{bagel,sensenovau1,symbioticmoe}. RP-MoE keeps attention and a shared expert common to both roles and specializes only the routed experts, whose pools it defines by token role: the prompt of a text-to-image sample uses understanding experts while its image uses generation experts, and the same roles drive RQ-Res.

\paragraph{Visual latents and end-to-end tokenizer training.} Latent generative models train an autoencoder once and freeze it \citep{latentdiffusion,sd3}. VAE-based UMMs inherit this practice \citep{showo2,bagel}, pixel-space UMMs remove the autoencoder \citep{tuna2,repforcing,pixelumm}, and TUNA and Harmon train the encoder above the VAE but not the VAE itself \citep{tuna,harmon}. Unified tokenizers inject semantics in a separate pretraining stage \citep{vilau,unitok,tokenflow,qlip,openvision3,glscl}, and VA-VAE aligns VAE latents with a vision foundation model \citep{vavae}. REPA-E \citep{repae} shows that back-propagating the diffusion loss into the VAE collapses the latent, a shortcut also analyzed in \citet{dsd,eostok}, and instead tunes the VAE through alignment to a frozen external encoder \citep{repa}. Our end-to-end unified VAE likewise keeps the generative gradient out of the VAE, but learns the latent online from the unified model's own understanding objective and a reconstruction loss.

\section{Preliminaries: A Shared Backbone with Token Roles}
\label{sec:method}
\label{sec:prelim}

\method unifies image understanding, generation, and editing in one backbone (Fig.~\ref{fig:fuxi_architecture}). This section describes the base architecture, its training losses, the token roles, and the setup of our ablations. Secs.~\ref{sec:roleres}--\ref{sec:uvae} then present the three levels of coordination, depth, width, and representation, each followed by its ablations, and Sec.~\ref{sec:exp} combines them and compares the full model with other unified models.

\paragraph{Architecture.} \method builds on unified visual representations for understanding and generation \citep{showo2,harmon,tuna}. A VAE encoder---the Wan2.2 VAE \citep{wan,wan22}, with $16\times$ spatial downsampling and 48 latent channels---maps an image $x$ to a continuous latent $z$, and a representation encoder stacked on the latent turns $z$ into visual tokens; this encoder is trained by both task losses. Visual and text tokens form a single sequence processed by a decoder-only LLM \citep{qwen25} under an omni-attention mask \citep{showo}: text tokens attend causally to all preceding tokens, while the tokens of each image also attend bidirectionally to one another. An LM head predicts text, and a flow head built from timestep-modulated Transformer blocks predicts visual velocity. We modify this design at three levels: how each layer fuses features from different depths (Sec.~\ref{sec:roleres}), how feed-forward capacity is allocated (Sec.~\ref{sec:rpmoe}), and how the VAE is trained end to end (Sec.~\ref{sec:uvae}).

\paragraph{Tasks.} For understanding, the clean latent of the input image is encoded, and the LM head is trained with next-token cross-entropy $\mathcal{L}_{\mathrm{CE}}$ on the response. For generation, we follow flow matching \citep{flowmatching,rectifiedflow}: the target latent is interpolated with Gaussian noise, $z_t=t\,z+(1-t)\,\epsilon$, where $t\in[0,1]$ goes from pure noise ($t=0$) to the clean latent ($t=1$), and $z_t$ is passed through the same representation encoder. Every image span begins with a timestep token ($t=1$ for clean images), and $t$ also modulates the flow head through adaptive layer normalization. The flow head predicts the velocity at the noisy target tokens,

\begin{equation}
\mathcal{L}_{\mathrm{flow}}=\mathbb{E}_{t,\epsilon}\,\big\|\hat v_\theta(z_t,t,c)-(z-\epsilon)\big\|_2^2 ,
\end{equation}
where $c$ denotes the context. At inference, the learned flow is integrated from noise and the result is decoded by the VAE decoder.

\paragraph{Token roles.} Each token is assigned a role $r\in\{\mathsf{U},\mathsf{G}\}$ that is fixed by the data format. The visual tokens of a generation sample take the generation role $\mathsf{G}$; all other tokens, including every text token and the visual tokens of images to be understood, take the understanding role $\mathsf{U}$. RQ-Res and RP-MoE condition on this single role assignment.

\paragraph{Ablation setup.} All ablations in this paper start from the same dense model built on Qwen2.5-1.5B \citep{qwen25}, with dense FFNs, the standard residual stream, and a frozen VAE, and differ only in the components under study. Each model is pretrained for 70K steps (about one epoch) on 172.0M internal image--text pairs and 7.2M text-only samples each from FineVision and LLaVA-OneVision; each image--text pair is used for captioning with probability 0.4 and for text-to-image generation otherwise. Pretraining uses global batches of 3,072 image samples and 1,024 text samples and AdamW with a constant learning rate of $10^{-4}$. Each model is then fine-tuned from its pretrained EMA weights for 27.2K steps, with a learning rate of $10^{-5}$ after a 2K-step warmup, on the same 33.5M-sample mixture of text, single- and multi-image understanding, and high-quality text-to-image data. All ablations use 64 nodes with two GB200 GPUs each and BF16 training.

\paragraph{Ablation evaluation.} Ablations are evaluated on three understanding benchmarks, MME-Perception \citep{mme}, GQA \citep{gqa}, and SEED-Bench (image) \citep{seedbench}, and on two generation benchmarks, GenEval \citep{geneval} and DPG-Bench \citep{ella}. We report the final non-EMA fine-tuned weights. Understanding uses greedy decoding; generation uses classifier-free guidance of 7.5 and four seeds per prompt.

\section{Depth: Role-Queried Attention Residuals}
\label{sec:roleres}

\paragraph{Motivation.} Understanding and generation distribute their learning across depth very differently: generation concentrates its gradient energy in the input-adjacent layers, while understanding spreads it across depth (Fig.~\ref{fig:joint_motivation}b). A standard residual stream nevertheless passes the same uniformly accumulated state to every layer and to both output heads. RQ-Res lets each role decide which depths to draw on.

\subsection{Method}

\paragraph{Residual readout.} We view the $L$ decoder layers as a sequence of $N=2L$ sublayers $f_1,\dots,f_N$ (attention and FFN), each adding an update $\delta_n$ to the residual stream. In a standard pre-norm Transformer, the input to sublayer $n$ is the plain sum $h_{n-1}=h_0+\sum_{m<n}\delta_m$: every sublayer, and finally both output heads, receive all earlier updates with equal weight. Attention Residuals \citep{attentionresiduals} instead let each sublayer retrieve its input from the residual history through a learned softmax. Since storing and attending over every earlier sublayer output is costly, the block variant partitions the sublayers into $B$ blocks and keeps one summary per completed block, $b_j=\sum_{m\in\text{block } j}\delta_m$. Before sublayer $n$ in block $j$, the candidate sources are

\begin{equation}
\mathcal{S}_n=\{\,h_0,\;b_1,\dots,b_{j-1},\;p_n\,\},
\end{equation}
where $h_0$ is the input embedding and $p_n$ is the partial sum of the updates already produced within block $j$ (absent for the first sublayer of a block).

\paragraph{Role-specific queries.} RQ-Res makes this retrieval role-dependent. Each readout point $n$ has two learned queries, $q_n^{\mathsf{U}}$ and $q_n^{\mathsf{G}}$, and each token forms its own sublayer input with the query of its role $r$:

\begin{equation}
\alpha_{n,i}^{r}=\frac{\exp\!\big((q_n^{r})^{\top}\,\mathrm{RMSNorm}_n(s_i)\big)}{\sum_{s_k\in\mathcal{S}_n}\exp\!\big((q_n^{r})^{\top}\,\mathrm{RMSNorm}_n(s_k)\big)},
\end{equation}
\begin{equation}
x_n^{r}=\sum_{s_i\in\mathcal{S}_n}\alpha_{n,i}^{r}\,s_i .
\end{equation}
The sublayer then computes $\delta_n=f_n(x_n)$, where each token uses the readout of its own role, and $\delta_n$ is added to the partial sum of the current block. The output of the last layer is formed in the same way: a final readout with its own pair of role queries combines $h_0$ and all block summaries $b_1,\dots,b_B$, and the result passes through the final RMSNorm to the LM head and the flow head.

\paragraph{Design.} Understanding and generation tokens read the same residual history and differ only in the query that weights it. Every layer is computed once on the full mixed sequence and shared by both tasks, with attention still exchanging information between the two kinds of tokens, but each token composes its own input at every depth. Generation tokens can thus keep drawing on shallow, spatially detailed features deep into the network, whereas understanding tokens can favor deeper, more abstract ones. The learned readout weights confirm this: the understanding queries assign larger weights to deep layers, and the generation queries to shallow layers (Fig.~\ref{fig:readout-weights}).

\paragraph{Initialization.} The queries are initialized to zero, so each readout starts as an equal-weight average of its sources. Since the sources together make up the standard residual state, this average differs from the standard input only in scale, which the RMSNorm before each sublayer removes. RQ-Res can therefore be inserted into a pretrained LLM without changing its behavior at initialization.

\subsection{Ablation: Where to Read and Whom to Condition On}
\label{sec:roleres-abl}

\begin{table}[t]
  \centering
  \caption{\textbf{Depth readout variants.} Final-layer variants aggregate the outputs of all layers once before the heads; every-sublayer variants retrieve block-wise residual sums before each attention and FFN sublayer, as in Attention Residuals~\citep{attentionresiduals}. The last row is \roleres.}
  \label{tab:ablation-depth}
  \small
  \begin{tabular}{ll*{5}{w{c}{1.3cm}}}
    \toprule
    Readout & Query & MME-P & GQA & SEED & GenEval & DPG \\
    \midrule
    \multicolumn{2}{l}{Dense baseline} & 1062.6 & 50.1 & 60.1 & 0.53 & 78.36 \\
    \midrule
    \multirow{3}{*}{Final layer} & shared & 1136.7 & 51.6 & 62.7 & \textbf{0.62} & 81.51 \\
    & per task & 1113.6 & 50.8 & 60.8 & 0.50 & 80.11 \\
    & per role & \textbf{1172.8} & 50.9 & 63.4 & 0.60 & 79.99 \\
    \midrule
    \multirow{2}{*}{Every sublayer} & shared & 983.9 & 48.3 & 55.8 & 0.49 & 77.70 \\
    & per role & 1165.8 & \textbf{51.9} & \textbf{66.6} & 0.61 & \textbf{81.95} \\
    \bottomrule
  \end{tabular}
\end{table}

Tab.~\ref{tab:ablation-depth} varies where the depth readout is applied (once at the final layer or before every sublayer) and how its query is assigned (shared by all tokens, per task, or per role). Even a single final-layer readout improves every understanding benchmark over the baseline, confirming that both tasks benefit from features beyond the last layer. Compared with task queries, which assign the generation query to every token of a generation sample, including its text prompt, role queries are better on four of five benchmarks, most clearly on GenEval (0.60 vs.\ 0.50). When the readout is applied at every sublayer, role conditioning becomes essential. The shared-query variant, which is the original block Attention Residuals \citep{attentionresiduals}, falls below the dense baseline on every benchmark: a single query must serve two roles with different depth preferences at every sublayer. With role queries, RQ-Res gives the best GQA, SEED, and DPG and improves over the final-layer role readout on four of five benchmarks.

\begin{figure}[t]
  \centering
  \includegraphics[width=0.6\linewidth]{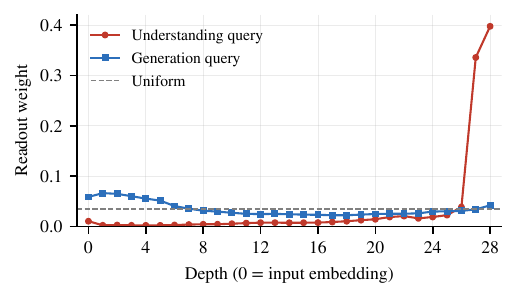}
  \caption{\textbf{Readout weights of the understanding and generation queries over depth.} Depth 0 is the input embedding and depth $\ell$ the output of layer $\ell$. Weights are averaged over the later part of training; the dashed line marks uniform weights.}
  \label{fig:readout-weights}
\end{figure}

\paragraph{Learned readout weights.} Fig.~\ref{fig:readout-weights} plots the readout weights that the understanding and generation queries assign to each depth, using the final-layer readout without blocks so that every layer is shown separately; the block readouts of RQ-Res follow the same pattern. The two queries learn clearly different depth distributions. The understanding query concentrates on the deepest layers, which carry the most abstract features, and gives about 73\% of its weight to the last two. The generation query spreads its weight more evenly over depth and gives more weight to the shallowest layers than to the middle ones, drawing on features that retain low-level spatial detail.

\section{Width: Role-Pooled Mixture-of-Experts}
\label{sec:rpmoe}

\paragraph{Motivation.} The parameters that matter most to each task overlap well beyond chance (Fig.~\ref{fig:joint_motivation}c), and in the feed-forward layers the understanding loss produces much larger gradients than the generation loss (Fig.~\ref{fig:joint_motivation}d). Generation-specific features must therefore be learned in capacity whose updates are dominated by understanding.

\subsection{Method}

\paragraph{Role-pooled routing.} RP-MoE replaces every feed-forward layer with a shared expert $E_s$ and two disjoint pools of routed experts, $\{E_i^{\mathsf{U}}\}_{i=1}^{K}$ and $\{E_i^{\mathsf{G}}\}_{i=1}^{K}$, each with its own router. Routing is done per token: a token $x$ of role $r$ selects experts only within its own pool,

\begin{equation}
s^{r}(x)=\sigma(W_r x),\qquad
\mathcal{I}_r(x)=\operatorname{TopK}\big(s^{r}(x)+b_r,\;k\big),
\end{equation}
\begin{equation}
y(x)=E_s(x)+\sum_{i\in\mathcal{I}_r(x)}\frac{s_i^{r}(x)}{\sum_{j\in\mathcal{I}_r(x)}s_j^{r}(x)}\,E_i^{r}(x),
\end{equation}
where $W_r$ is the router of pool $r$, $\sigma$ is the sigmoid function, $s^{r}(x)\in\mathbb{R}^{K}$ are the routing scores, $b_r\in\mathbb{R}^{K}$ is a per-expert bias used only for load balancing, and $\mathcal{I}_r(x)$ indexes the $k$ selected experts, whose outputs are mixed with their normalized scores. We use $K=4$ and $k=2$, so every token activates the shared expert and two experts of its own role.

\paragraph{Per-pool balancing.} The bias $b_r$ acts as a per-expert offset to the selection threshold. It affects only which experts are selected, not their mixture weights, and is updated without an auxiliary loss \citep{lossfree2024,deepseekv3}. Once per optimizer step, $b_r\leftarrow b_r+\gamma\,\operatorname{sign}(\bar n^{r}-n^{r})$, followed by mean-centering, where $n^{r}$ is the number of tokens of role $r$ assigned to each expert in the global batch and $\bar n^{r}$ is its mean over the pool, so overloaded experts become harder to select and underloaded ones easier. Each pool is thus balanced separately over the tokens of its own role.

\paragraph{Design.} The shared expert carries the knowledge both tasks rely on, while the role pools give each task capacity in which its updates are not dominated by the other. We define the pools by token role: text and the visual tokens of images to be understood mainly carry high-level semantics, whereas the visual tokens being generated must capture low-level spatial detail. The former share the understanding pool, and only the latter use the generation pool.

\paragraph{Initialization.} All experts are upcycled \citep{upcycling} from the dense FFN of the pretrained model, with their output projections scaled by $1/2$. Since the mixture weights sum to one, each RP-MoE layer reproduces the dense FFN it replaces at initialization, so with RQ-Res (Sec.~\ref{sec:roleres}) the converted backbone starts as the pretrained LLM.

\subsection{Ablation: How to Route and Which Layers to Convert}
\label{sec:rpmoe-abl}

\begin{table}[t]
  \centering
  \caption{\textbf{Expert routing and MoE layers.} All MoE variants use one always-active shared expert and eight routed experts per MoE layer with top-2 routing; the first two variants route over one shared pool balanced per role or globally, whereas role pools explicitly split the routed experts into understanding and generation pools (4+4, or 5+3 in favor of understanding), and task pools assign all tokens of a sample to the pool of its task. The bottom group applies role pools to more layers. The last row is \rpmoe.}
  \label{tab:ablation-width}
  \small
  \begin{tabular}{ll*{5}{w{c}{1.3cm}}}
    \toprule
    MoE layers & Routing & MME-P & GQA & SEED & GenEval & DPG \\
    \midrule
    \multicolumn{2}{l}{Dense baseline} & 1062.6 & 50.1 & 60.1 & 0.53 & 78.36 \\
    \midrule
    \multirow{5}{*}{Last 5} & shared pool, per-role balancing & 1167.3 & 51.3 & 62.3 & 0.56 & 80.40 \\
    & shared pool, global balancing & 977.9 & 51.9 & 61.0 & 0.62 & 80.51 \\
    & task pools (4+4) & \textbf{1227.8} & \textbf{53.6} & \textbf{67.6} & 0.66 & 80.13 \\
    & role pools (5+3) & 1095.7 & 50.3 & 61.4 & 0.66 & 82.05 \\
    & role pools (4+4) & 1091.8 & 51.1 & 61.2 & 0.67 & 81.62 \\
    \midrule
    Last 10 & role pools (4+4) & 1112.7 & 51.8 & 60.9 & 0.68 & 82.98 \\
    All 28 & role pools (4+4) & 1211.5 & 53.4 & 64.4 & \textbf{0.74} & \textbf{83.83} \\
    \bottomrule
  \end{tabular}
\end{table}

Tab.~\ref{tab:ablation-width} first compares three routing schemes in the last five layers with the same activated and total parameters. With per-role balancing, both roles share one pool of routed experts, and each role has its own balancing bias that spreads its tokens evenly over all experts. Every expert thus still serves both tasks, so generation still competes with understanding for capacity inside each expert: understanding improves, but generation improves only slightly (GenEval 0.56). With a single global balancing bias, the routers learn on their own which experts serve understanding and which serve generation: of the 40 routed experts in the last five layers, 26 lean toward understanding tokens and 14 toward generation tokens. This specialization improves generation (GenEval 0.62), but some understanding benchmarks such as MME-P drop. Role pools explicitly assign experts to the two roles and balance each pool separately, giving the best generation of the three (GenEval 0.67, DPG 81.6) with understanding above the baseline. Shifting the pool sizes toward understanding (5+3) gives no clear benefit. Pools defined by the task of the sample, which send the text prompt of a generation sample to the generation pool, favor understanding, giving the best MME-P, GQA, and SEED but a lower GenEval and DPG than role pools; we use role pools so that \rpmoe{} conditions on the same roles as \roleres. Extending role pools to the last ten and then all layers improves generation monotonically (GenEval 0.67 $\rightarrow$ 0.68 $\rightarrow$ 0.74, DPG 81.6 $\rightarrow$ 83.0 $\rightarrow$ 83.8), and the all-layer version also gives the largest gains on MME-P, GQA, and SEED among the role-pool variants.

\section{Representation: End-to-End Unified VAE}
\label{sec:uvae}

\paragraph{Motivation.} In UMMs built on a unified visual representation, such as Show-o2 \citep{showo2} and TUNA \citep{tuna}, understanding sees the image only through the VAE latent, yet the VAE is trained for reconstruction alone and kept frozen, so understanding cannot be optimized end to end. We therefore train the VAE inside the unified model with the understanding loss. This lets the latent retain what understanding needs and also gives it semantic supervision, which prior work finds makes the latent easier for generation to learn \citep{vavae,repae,rae,svg}. A reconstruction loss preserves the VAE's ability to encode and decode images, while the generation loss is kept out of the VAE.

\subsection{Method}

\paragraph{Latents.} Let $q_\phi(z\mid x)=\mathcal{N}\big(\mu_\phi(x),\sigma_\phi^2(x)\big)$ be the encoder posterior and $D_\psi$ the decoder. Understanding and generation consume the posterior mean, $z=\mu_\phi(x)$, whereas reconstruction decodes a posterior sample; feeding posterior samples to the tasks makes the generation loss much harder to optimize (Sec.~\ref{sec:uvae-abl}).

\paragraph{What shapes the latent.} Understanding and reconstruction update the VAE, whereas generation only reads it.

\begin{itemize}
  \item \emph{Understanding.} The cross-entropy loss back-propagates through the LLM and the representation encoder into the VAE encoder.
  \item \emph{Reconstruction.} A reconstruction loss on a posterior sample $\tilde z=\mu_\phi(x)+\sigma_\phi(x)\odot\epsilon$ updates both the encoder and the decoder and keeps the latent decodable:

\begin{equation}
\mathcal{L}_{\mathrm{rec}}=\lambda_{1}\,\big\|x-D_\psi(\tilde z)\big\|_1+\lambda_{\mathrm{P}}\,\mathcal{L}_{\mathrm{LPIPS}}\big(x,D_\psi(\tilde z)\big),
\end{equation}
where LPIPS \citep{lpips} is a perceptual loss. We omit the KL term, which would push the nearly deterministic pretrained posterior toward higher variance (Sec.~\ref{sec:uvae-abl}).
  \item \emph{Generation.} The flow trajectory and its target are built from $\operatorname{sg}(\mu_\phi(x))$, which blocks the generation gradient to the VAE. Since this target is produced by the encoder, letting the generation loss update the encoder would allow it to lower the loss by making the target easier to predict, for example by collapsing all latents toward the same value, instead of learning to generate \citep{repae,dsd}. Removing this stop-gradient indeed collapses generation in our experiments (Sec.~\ref{sec:uvae-abl}).
\end{itemize}


\subsection{Ablation: Which Gradients May Shape the Latent}
\label{sec:uvae-abl}

\begin{table}[t]
  \centering
  \caption{\textbf{Training the VAE end-to-end.} The first column lists the losses that update the VAE; the frozen VAE is the dense baseline, and cross-entropy + reconstruction is the \uvae.}
  \label{tab:ablation-vae}
  \small
  \begin{tabular}{l*{5}{w{c}{1.3cm}}}
    \toprule
    VAE updated by & MME-P & GQA & SEED & GenEval & DPG \\
    \midrule
    None (frozen) & 1062.6 & 50.1 & 60.1 & 0.53 & 78.36 \\
    Reconstruction & 1065.8 & 49.6 & 60.3 & 0.52 & 78.85 \\
    Cross-entropy + reconstruction (ours) & \textbf{1154.9} & \textbf{50.3} & \textbf{60.7} & \textbf{0.62} & \textbf{81.38} \\
    Cross-entropy + reconstruction + flow matching & 1055.4 & 48.8 & 58.0 & 0.03 & 28.62 \\
    \bottomrule
  \end{tabular}
\vspace{-0.2cm}
\end{table}

Tab.~\ref{tab:ablation-vae} compares a frozen VAE with three ways of training it. The end-to-end unified VAE, updated by the understanding and reconstruction losses, improves all five benchmarks over the frozen VAE, with the largest gains on MME-P (+92), GenEval (+0.09), and DPG (+3.0). Generation benefits even though its own loss never reaches the VAE. Letting the flow gradient also update the VAE collapses generation (GenEval 0.03, DPG 28.6) and pulls all understanding metrics below the baseline, confirming that the flow loss must be kept out of the VAE. The adapted VAE still reconstructs images well, with improved pixel-level fidelity (Tab.~\ref{tab:vae-recon}).

\begin{table}[t]
  \centering
  \caption{\textbf{Reconstruction on ImageNet.} Results on the 50K validation images at $512{\times}512$.}
  \label{tab:vae-recon}
  \small
  \setlength{\tabcolsep}{3pt}
  \begin{tabular}{lccccc}
    \toprule
    VAE & L1$\downarrow$ & PSNR$\uparrow$ & SSIM$\uparrow$ & LPIPS$\downarrow$ & rFID$\downarrow$ \\
    \midrule
    Original Wan2.2 VAE & 0.0179 & 32.49 & 0.887 & 0.0670 & 0.13 \\
    End-to-end unified VAE & 0.0159 & 33.59 & 0.905 & 0.0700 & 0.18 \\
    \bottomrule
  \end{tabular}
\end{table}

\paragraph{Reconstruction.} As Tab.~\ref{tab:vae-recon} shows, on the 50K ImageNet validation images at $512{\times}512$, the end-to-end unified VAE reduces the L1 reconstruction error by 11\% and improves PSNR by 1.1 dB and SSIM by 0.018 relative to the original VAE, while LPIPS increases by 4.5\% and reconstruction FID changes from 0.13 to 0.18. Both rFID values are well below 1, so the absolute difference is small. Moreover, the unified VAE is trained to serve understanding and generation rather than reconstruction alone, and training it end to end improves generation (Tab.~\ref{tab:ablation-vae}).

\paragraph{Posterior mean for task inputs.} The pretrained Wan2.2 posterior is nearly deterministic, with a standard deviation of about $5\times10^{-5}$. When both tasks consumed posterior samples and the reconstruction loss kept the KL term, this standard deviation grew to about $0.33$ within 15K steps, so the generation target was re-sampled with substantial noise at every forward pass and the flow loss stayed far above that of the frozen-VAE baseline. Feeding the posterior mean to both tasks and removing the KL term closed most of this gap; all end-to-end VAE results in this paper use this setting.

\section{Experiments}
\label{sec:exp}

\begin{table}[t]
  \centering
  \caption{\textbf{Adding the three levels of coordination one at a time.} Each row adds one module to the row above; the last row is the full \method model.}
  \label{tab:ablation-components}
  \small
  \begin{tabular}{l*{5}{w{c}{1.3cm}}}
    \toprule
    Model & MME-P & GQA & SEED & GenEval & DPG \\
    \midrule
    Dense baseline & 1062.6 & 50.1 & 60.1 & 0.53 & 78.36 \\
    + \roleres & 1165.8 & 51.9 & 66.6 & 0.61 & 81.95 \\
    + \roleres + \rpmoe & 1243.0 & 54.3 & 67.5 & 0.71 & 84.34 \\
    + \roleres + \rpmoe + Unified VAE & \textbf{1245.8} & \textbf{55.9} & \textbf{69.1} & \textbf{0.83} & \textbf{85.05} \\
    \bottomrule
  \end{tabular}
\end{table}

\begin{table*}[t]
  \centering
  \caption{\textbf{Comparison with unified models on understanding benchmarks.} We group models by base LLM size because total model size is not comparable across different architectures, whereas the base LLM is well defined. Within each group, the best result is in bold and the second best is underlined. $^\ddagger$MoE LLM with 2.8B activated parameters. $^*$Evaluated by us with the released model.}
  \label{tab:main}
  \small
  \setlength{\tabcolsep}{2.6pt}
  \resizebox{\textwidth}{!}{%
  \begin{tabular}{l|c|cccccccccc}
    \toprule
    Model & LLM & GQA & MME-P & OCRBench & ChartQA & MMStar & MMMU & AI2D & RWQA & SEED & SEED2+ \\
    \midrule
    \rowcolor{gray!15}\multicolumn{12}{l}{\textit{Base LLM $\leq$ 1.5B}} \\
    Show-o~\citep{showo} & 1.3B & 58.0 & 1097.2 & -- & -- & -- & 27.4 & -- & -- & 51.5 & -- \\
    JanusFlow~\citep{janusflow} & 1.3B & 60.3 & 1333.1 & 53.2 & 42.4 & 40.6 & 29.3 & 54.2 & 41.2 & 70.5 & 39.8 \\
    Janus-Pro~\citep{januspro} & 1.5B & 59.3 & 1444.0 & 48.7 & 23.4 & 43.1 & 36.3 & 64.5 & 52.6 & 68.3 & -- \\
    Harmon~\citep{harmon} & 1.5B & 58.9 & 1155.0 & 11.2 & 29.8 & 35.3 & 38.9 & 57.0 & 49.8 & 67.1 & \underline{41.6} \\
    Show-o2~\citep{showo2} & 1.5B & 60.0 & 1450.9 & 24.5 & 40.0 & 43.4 & 37.1 & 69.0 & 56.5 & 65.6 & -- \\
    TUNA~\citep{tuna} & 1.5B & \underline{61.4} & 1461.5 & \underline{71.9} & \textbf{82.1} & \underline{54.6} & \underline{39.1} & 71.4 & \underline{62.5} & 69.3 & -- \\
    OneCAT~\citep{onecat} & 1.5B & 60.9 & \textbf{1509.0} & -- & 76.2 & -- & 39.0 & \underline{72.4} & -- & \underline{70.9} & -- \\
    \method-Base (ours) & 1.5B & \textbf{62.1} & \underline{1472.2} & \textbf{76.6} & \underline{81.2} & \textbf{57.3} & \textbf{42.6} & \textbf{75.4} & \textbf{68.9} & \textbf{75.0} & \textbf{59.4} \\
    \midrule
    \rowcolor{gray!15}\multicolumn{12}{l}{\textit{Base LLM $\geq$ 7B}} \\
    Emu3~\citep{emu3} & 8B & 60.3 & -- & 68.7 & 69.4 & -- & 31.6 & 70.0 & 57.4 & 68.2 & 44.6 \\
    Janus-Pro~\citep{januspro} & 7B & 62.0 & 1567.1 & 59.0 & 25.8 & 48.3 & 41.0 & 71.3 & 58.0 & 72.1 & 56.3 \\
    Show-o2~\citep{showo2} & 7B & 63.1 & 1620.5 & 32.4 & 52.3 & 56.6 & 48.9 & 78.6 & 64.7 & 69.8 & 61.3 \\
    Mogao~\citep{mogao} & 7B & 60.9 & 1592.0 & -- & -- & -- & 44.2 & -- & -- & 74.6 & -- \\
    BAGEL~\citep{bagel} & 7B & \textbf{66.4} & \underline{1687.0} & 73.3 & 78.5 & 68.0$^*$ & 55.3 & 89.2 & 72.8 & \underline{78.5} & \textbf{71.9} \\
    Ming-UniVision~\citep{mingunivision} & 16.8B$^\ddagger$ & 59.4 & -- & 72.4 & 76.7 & -- & 40.3 & 82.8 & 59.1 & -- & 56.8 \\
    TUNA~\citep{tuna} & 7B & 63.9 & 1641.5 & 74.3 & \underline{85.8} & 61.2 & 49.8 & 79.3 & 66.1 & 74.7 & 52.7 \\
    TUNA-2~\citep{tuna2} & 7B & \underline{65.0} & -- & 79.7 & 85.6 & -- & 50.7 & 79.6 & 67.7 & -- & 61.1 \\
    PixelUMM~\citep{pixelumm} & 8B & 61.9 & 1508.2$^*$ & 78.0 & 83.0 & 54.0 & 41.7 & 80.1 & 71.6 & 70.4 & 64.5 \\
    SenseNova-U1.5~\citep{sensenovau15} & 8B & 58.3$^*$ & 1665.2$^*$ & \underline{82.5} & 82.4$^*$ & \underline{77.5} & \underline{73.9} & \textbf{92.0} & \underline{73.5}$^*$ & 78.4$^*$ & 67.9$^*$ \\
    \method-Pro (ours) & 9B & 64.7 & \textbf{1746.1} & \textbf{86.0} & \textbf{86.7} & \textbf{79.3} & \textbf{75.0} & \underline{89.4} & \textbf{76.5} & \textbf{80.4} & \underline{71.2} \\
    \bottomrule
  \end{tabular}}
\end{table*}

\begin{table*}[t]
  \centering
  \caption{\textbf{Comparison with unified models on text-to-image generation.} GenEval~\citep{geneval} reports the single object, two object, counting, colors, position, and color attribution scores and the overall score; DPG-Bench~\citep{ella} reports the global, entity, attribute, relation, and other scores and the overall score. Models are grouped by base LLM size as in Tab.~\ref{tab:main}. Within each group, the best result is in bold and the second best is underlined.}
  \label{tab:gen}
  \small
  \setlength{\tabcolsep}{2.6pt}
  \resizebox{\textwidth}{!}{%
  \begin{tabular}{l|c|ccccccc|cccccc}
    \toprule
    \raisebox{-.5\normalbaselineskip}[0pt][0pt]{Model} & \raisebox{-.5\normalbaselineskip}[0pt][0pt]{LLM} & \multicolumn{7}{c|}{GenEval} & \multicolumn{6}{c}{DPG-Bench} \\
    \cmidrule(lr){3-9} \cmidrule(lr){10-15}
    & & Single & Two & Count. & Colors & Pos. & Attr. & Overall & Global & Entity & Attr. & Rel. & Other & Overall \\
    \midrule
    \rowcolor{gray!15}\multicolumn{15}{l}{\textit{Base LLM $\leq$ 1.5B}} \\
    Show-o~\citep{showo} & 1.3B & 0.98 & 0.80 & 0.66 & 0.84 & 0.31 & 0.50 & 0.68 & -- & -- & -- & -- & -- & -- \\
    Janus-Pro~\citep{januspro} & 1.5B & 0.98 & 0.82 & 0.51 & \underline{0.89} & 0.65 & 0.56 & 0.73 & -- & -- & -- & -- & -- & -- \\
    Harmon~\citep{harmon} & 1.5B & \underline{0.99} & 0.86 & 0.66 & 0.85 & 0.74 & 0.48 & 0.76 & -- & -- & -- & -- & -- & -- \\
    Show-o2~\citep{showo2} & 1.5B & \underline{0.99} & 0.86 & 0.55 & 0.86 & 0.46 & 0.63 & 0.73 & 87.53 & \underline{90.38} & \underline{91.34} & 90.30 & \textbf{91.21} & 85.02 \\
    TUNA~\citep{tuna} & 1.5B & \textbf{1.00} & \underline{0.94} & \textbf{0.83} & \textbf{0.91} & \underline{0.81} & \underline{0.79} & \textbf{0.88} & \underline{88.87} & 90.32 & \textbf{91.71} & \underline{91.79} & \underline{90.14} & \underline{86.03} \\
    OneCAT~\citep{onecat} & 1.5B & \underline{0.99} & 0.92 & \textbf{0.83} & \textbf{0.91} & 0.72 & 0.75 & \underline{0.85} & \textbf{90.48} & 86.70 & 86.75 & 89.32 & 84.93 & 81.72 \\
    \method-Base (ours) & 1.5B & \textbf{1.00} & \textbf{0.96} & \underline{0.79} & \underline{0.89} & \textbf{0.83} & \textbf{0.80} & \textbf{0.88} & 83.59 & \textbf{92.18} & 89.94 & \textbf{93.85} & 86.00 & \textbf{86.83} \\
    \midrule
    \rowcolor{gray!15}\multicolumn{15}{l}{\textit{Base LLM $\geq$ 7B}} \\
    Emu3~\citep{emu3} & 8B & \underline{0.99} & 0.81 & 0.42 & 0.80 & 0.49 & 0.45 & 0.66 & 87.54 & 87.17 & 86.33 & 90.61 & 89.75 & 81.60 \\
    Janus-Pro~\citep{januspro} & 7B & \underline{0.99} & 0.89 & 0.59 & 0.90 & 0.79 & 0.66 & 0.80 & 86.90 & 88.90 & 89.40 & 89.32 & 89.48 & 84.19 \\
    Show-o2~\citep{showo2} & 7B & \textbf{1.00} & 0.87 & 0.58 & 0.92 & 0.52 & 0.62 & 0.76 & 89.00 & 91.78 & 89.96 & 91.81 & 91.64 & 86.14 \\
    Mogao~\citep{mogao} & 7B & \textbf{1.00} & \textbf{0.97} & 0.83 & \underline{0.93} & 0.84 & 0.80 & 0.89 & 82.37 & 90.03 & 88.26 & 93.18 & 85.40 & 84.33 \\
    BAGEL~\citep{bagel} & 7B & 0.98 & 0.95 & 0.84 & \textbf{0.95} & 0.78 & 0.77 & 0.88 & 88.94 & 90.37 & 91.29 & 90.82 & 88.67 & 85.07 \\
    Ming-UniVision~\citep{mingunivision} & 16.8B & \textbf{1.00} & 0.93 & 0.59 & \underline{0.93} & \textbf{0.92} & 0.70 & 0.85 & -- & -- & -- & -- & -- & 82.12 \\
    TUNA~\citep{tuna} & 7B & \textbf{1.00} & \textbf{0.97} & 0.81 & 0.91 & 0.88 & \underline{0.83} & 0.90 & \textbf{90.42} & 91.68 & 90.94 & 91.87 & 90.73 & 86.76 \\
    TUNA-2~\citep{tuna2} & 7B & \underline{0.99} & \underline{0.96} & 0.80 & 0.91 & 0.84 & 0.76 & 0.87 & \underline{89.50} & 91.40 & \textbf{92.07} & 91.91 & 88.81 & 86.54 \\
    PixelUMM~\citep{pixelumm} & 8B & \underline{0.99} & 0.95 & 0.65 & 0.84 & 0.55 & 0.64 & 0.77 & 88.87 & 88.92 & 90.00 & 92.53 & \textbf{92.62} & 85.74 \\
    SenseNova-U1.5~\citep{sensenovau15} & 8B & \textbf{1.00} & \textbf{0.97} & \textbf{0.93} & 0.92 & \textbf{0.92} & 0.81 & \textbf{0.92} & 86.54 & \textbf{93.61} & \underline{91.52} & \underline{93.33} & \underline{92.13} & \textbf{88.11} \\
    \method-Pro (ours) & 9B & \textbf{1.00} & \textbf{0.97} & \underline{0.89} & 0.88 & \underline{0.90} & \textbf{0.84} & \underline{0.91} & 86.32 & \underline{92.94} & 91.01 & \textbf{95.36} & 85.60 & \underline{87.76} \\
    \bottomrule
  \end{tabular}}
\end{table*}

\begin{table*}[t]
  \centering
  \caption{\textbf{Comparison with unified models on image editing.} ImgEdit-Bench~\citep{imgedit} reports the Add, Adjust, Extract, Replace, Remove, Background, Style, Hybrid, and Action scores and the overall score; SC, PQ, and Overall are the semantic consistency, perceptual quality, and overall scores on GEdit-Bench-EN~\citep{step1xedit}. The best result in each column is in bold and the second best is underlined.}
  \label{tab:edit}
  \small
  \setlength{\tabcolsep}{3pt}
  \resizebox{\textwidth}{!}{%
  \begin{tabular}{l|c|cccccccccc|ccc}
    \toprule
    \raisebox{-.5\normalbaselineskip}[0pt][0pt]{Model} & \raisebox{-.5\normalbaselineskip}[0pt][0pt]{LLM} & \multicolumn{10}{c|}{ImgEdit-Bench} & \multicolumn{3}{c}{GEdit-Bench-EN} \\
    \cmidrule(lr){3-12} \cmidrule(lr){13-15}
    & & Add & Adj. & Ext. & Rep. & Rm. & Bg. & Sty. & Hyb. & Act. & Overall & SC & PQ & Overall \\
    \midrule
    OmniGen~\citep{omnigen} & 3.8B & 3.47 & 3.04 & 1.71 & 2.94 & 2.43 & 3.21 & 4.19 & 2.24 & 3.38 & 2.96 & 5.96 & 5.89 & 5.06 \\
    BAGEL~\citep{bagel} & 7B & 3.56 & 3.31 & 1.70 & 3.30 & 2.62 & 3.24 & 4.49 & 2.38 & 4.17 & 3.20 & 7.36 & 6.83 & 6.52 \\
    UniWorld-V1~\citep{uniworld} & 7B & 3.82 & 3.64 & 2.27 & 3.47 & 3.24 & 2.99 & 4.21 & 2.96 & 2.74 & 3.26 & 4.93 & \underline{7.43} & 4.85 \\
    OmniGen2~\citep{omnigen2} & 3B & 3.57 & 3.06 & 1.77 & 3.74 & 3.20 & 3.57 & \textbf{4.81} & 2.52 & \underline{4.68} & 3.44 & 7.16 & 6.77 & 6.41 \\
    TUNA~\citep{tuna} & 7B & \underline{4.46} & \textbf{4.52} & \underline{2.47} & \textbf{4.68} & \textbf{4.58} & \textbf{4.56} & \underline{4.73} & \textbf{4.07} & \textbf{4.69} & \textbf{4.31} & \underline{7.79} & \textbf{7.48} & \underline{7.29} \\
    TUNA-2~\citep{tuna2} & 7B & 4.34 & 4.13 & 2.22 & 4.53 & 4.42 & 4.36 & 4.58 & \underline{3.91} & 4.28 & 4.09 & -- & -- & -- \\
    \midrule
    \method-Base (ours) & 1.5B & \textbf{4.64} & \underline{4.35} & \textbf{2.97} & \underline{4.66} & \underline{4.51} & \underline{4.38} & 4.65 & 3.32 & 4.66 & \underline{4.24} & \textbf{8.59} & 7.21 & \textbf{7.59} \\
    \bottomrule
  \end{tabular}}
\end{table*}

\subsection{Combining the Three Levels}
\label{sec:combine}

Starting from the dense baseline of our ablations (Sec.~\ref{sec:prelim}), Tab.~\ref{tab:ablation-components} adds the three levels of coordination one at a time. RQ-Res improves every benchmark over the dense baseline, most notably MME-P (+103) and SEED (+6.5), and raises GenEval from 0.53 to 0.61, benefiting from letting each role draw on features from different depths. Adding RP-MoE mainly strengthens generation (GenEval 0.71, DPG 84.3) while further improving MME-P, GQA, and SEED, as separate expert pools reduce the competition between the two tasks for feed-forward capacity. The end-to-end unified VAE then improves both tasks again, lifting GenEval to 0.83 and DPG to 85.1 together with GQA and SEED, as the shared latent, now also shaped by understanding, carries more semantic information for both tasks. Each level thus improves every benchmark over the previous row.

\subsection{Setup}
\label{sec:setup}

We train two versions with tri-level coordination (in each layer of RP-MoE, one shared expert and $4{+}4$ routed experts; each token activates the shared expert and two routed experts of its role): \method-Base, with 11B total and 4B activated parameters (11B-A4B), and \method-Pro (48B-A19B). \method-Base is built on Qwen2.5-1.5B \citep{qwen25}, the LLM base of many prior unified models, including Show-o2~\citep{showo2}, Harmon~\citep{harmon}, TUNA~\citep{tuna}, and BAGEL~\citep{bagel}, which makes comparisons with them more direct; \method-Pro is built on the more recent and stronger Qwen3.5-9B \citep{qwen35}. The representation encoder is SigLIP 2 \citep{siglip2} for \method-Base and the native vision encoder of Qwen3.5 for \method-Pro, each adapted to read the VAE latent. Other implementation details are given in Appendix~\ref{app:implementation}.

\paragraph{\method-Base.} \method-Base is trained in two stages on 512 GB200 GPUs with AdamW, and we keep an exponential moving average (EMA) of the weights with a decay of 0.9999. In the first stage, all parameters, including the VAE, are pretrained for 200K steps with a global batch of 4,608 and a constant learning rate of $10^{-4}$ ($10^{-5}$ for the VAE). Text-only data from FineVision \citep{finevision}, LLaVA-OneVision \citep{llavaonevision}, and Nemotron \citep{llamanemotron} make up 20\% of the samples, and the rest are internal image--text pairs used for text-to-image generation (60\%) and captioning (40\%). The second stage fine-tunes the model for 200K steps in total with a peak learning rate of $10^{-5}$, using linear warmup followed by cosine decay. It first trains on text-only data, single- and multi-image instruction data (LLaVA-OneVision-1.5 \citep{llavaov15}, MAmmoTH-VL \citep{mammothvl}, FineVision \citep{finevision}, Honey-Data \citep{bee}, and Honey-Data-V2), and high-quality text-to-image data from public and internal sources. Image editing data, including GPT-Image-Edit \citep{gptimageedit}, Pico-Banana-400K \citep{picobanana}, a subset of ImgEdit \citep{imgedit}, and internal pairs, are added in the later part of this stage.

\paragraph{\method-Pro.} \method-Pro is initialized from Qwen3.5-9B, and its training aims to add generation ability while preserving the original understanding performance of Qwen3.5. A newly added input adapter maps the VAE latent to the native vision encoder. Training uses AdamW and proceeds in three stages.

\paragraph{\method-Pro, stage 1: vision encoder adaptation.} Only the adapter, the vision encoder, and the projector are trained, and the LLM is frozen, so the understanding ability of Qwen3.5 is preserved as long as the visual features it receives are preserved. The original vision encoder applied to the RGB image serves as the teacher, and the loss is the relative mean squared error to its features at the adapter and projector outputs. The adapter is first trained alone and then together with the vision encoder and the projector, for about 6K steps in total. In the next 6K steps, the encoder output on noisy latents of generation images is also aligned with the teacher output on the clean image, so that the encoder adapts to the noisy inputs used in generation. The training images include natural images, documents, charts, scene text, screenshots, and rendered text and formulas.

\paragraph{\method-Pro, stage 2: generation pretraining.} All backbone parameters on the understanding path, namely the attention and Gated DeltaNet layers, the native FFNs, the normalization layers, the embeddings, and the LM head, are frozen, and the newly added parameters act only on generation tokens, so understanding outputs can change only through the shared adapter, vision encoder, and projector. The newly added generation parameters are trained with the flow-matching loss: the generation experts (initialized from copies of the native FFNs), the generation queries of RQ-Res, the input and output projections of the generation path, and the flow head. The adapter and the vision encoder continue to be trained; to keep the understanding features aligned, the feature-alignment loss of the previous stage is kept on understanding images, and the gradient from generation to the vision encoder is down-scaled. This stage runs for about 100K steps, on a mixture of pretraining image--text pairs and high-quality text-to-image data.

\paragraph{\method-Pro, stage 3: joint fine-tuning.} The attention and Gated DeltaNet layers and the VAE are unfrozen. Understanding experts and understanding queries are added with an initialization that leaves the model output unchanged: each understanding expert is a copy of the native FFN with its output projection set to zero, and each understanding query enters through a gate initialized to zero. The model is then trained on generation, image understanding, and text-only data for about 100K steps. Understanding and text-only samples are trained with the cross-entropy loss and a KL-divergence distillation loss toward the original Qwen3.5-9B, and the feature-alignment loss on understanding images is kept. As for \method-Base, we keep an EMA of the weights with a decay of 0.9999.

\subsection{Main Results}
\label{sec:main}

Tab.~\ref{tab:main} compares \method with native unified models of similar scale on ten understanding benchmarks, GQA \citep{gqa}, MME-Perception \citep{mme}, OCRBench \citep{ocrbench}, ChartQA \citep{chartqa}, MMStar \citep{mmstar}, MMMU (val) \citep{mmmu}, AI2D \citep{ai2d}, RealWorldQA \citep{realworldqa}, SEED-Bench (image) \citep{seedbench}, and SEED-Bench2-Plus \citep{seedbench2plus}. With a 1.5B LLM, \method-Base achieves the best or second-best result on every understanding benchmark. Compared with TUNA, which uses the same kind of unified visual representation,  it improves SEED by 5.7 and OCRBench by 4.7. \method-Pro largely preserves the understanding ability of its base LLM, Qwen3.5-9B. Among models with a 7B or larger LLM, it achieves the best results on most understanding benchmarks, such as MME-P, OCRBench, and ChartQA. \method-Pro also inherits the reasoning ability of Qwen3.5, which allows it to surpass SenseNova-U1.5 on MMStar and MMMU in thinking mode.

Tab.~\ref{tab:gen} compares text-to-image generation. At the 1.5B scale, \method-Base matches the best GenEval \citep{geneval} score of 0.88 and achieves the highest DPG-Bench \citep{ella} score of 86.83. \method-Pro also achieves strong generation scores (GenEval 0.91, DPG 87.76), second only to SenseNova-U1.5, which uses reinforcement learning to improve generation. Tab.~\ref{tab:edit} compares image editing on ImgEdit-Bench \citep{imgedit} and GEdit-Bench \citep{step1xedit}. With a 1.5B LLM, \method-Base approaches the 7B TUNA model on ImgEdit and achieves the highest GEdit overall score among the compared UMMs. Fig.~\ref{fig:teaser} shows generation and editing examples, with more in the appendix.

\subsection{Video Understanding and Generation}
\label{sec:video}

\begin{table}[t]
  \centering
  \caption{\textbf{Comparison with unified models on video understanding.} LongVideoBench is evaluated on the validation set without subtitles. Models are grouped by base LLM size; within each group, the best result is in bold and the second best is underlined.}
  \label{tab:video-und}
  \small
  \setlength{\tabcolsep}{6pt}
  \begin{tabular}{l|c|ccc}
    \toprule
    Model & LLM & MVBench & LongVideoBench & LVBench \\
    \midrule
    \rowcolor{gray!15}\multicolumn{5}{l}{\textit{Base LLM $\leq$ 1.5B}} \\
    Show-o2~\citep{showo2} & 1.5B & 49.8 & 49.2 & -- \\
    TUNA~\citep{tuna} & 1.5B & \underline{54.4} & \textbf{49.7} & \underline{27.4} \\
    \method-Video (ours) & 1.5B & \textbf{57.7} & \underline{49.4} & \textbf{33.4} \\
    \midrule
    \rowcolor{gray!15}\multicolumn{5}{l}{\textit{Base LLM $\geq$ 7B}} \\
    Show-o2~\citep{showo2} & 7B & \underline{55.8} & \underline{55.5} & -- \\
    HaploOmni~\citep{haploomni} & 7B & 52.9 & -- & -- \\
    PixelUMM~\citep{pixelumm} & 8B & \textbf{70.5} & \textbf{59.6} & 40.4 \\
    \bottomrule
  \end{tabular}
\end{table}

\begin{table*}[t]
  \centering
  \caption{\textbf{Comparison with unified models on VBench.} QS: quality score, SS: semantic score, SC: subject consistency, BC: background consistency, TF: temporal flickering, MS: motion smoothness, DD: dynamic degree, AQ: aesthetic quality, IQ: imaging quality, OC: object class, MO: multiple objects, HA: human action, C: color, SR: spatial relationship, S: scene, AS: appearance style, TS: temporal style, OC$'$: overall consistency. Models are grouped by base LLM size; within each group, the best result is in bold and the second best is underlined.}
  \label{tab:vbench}
  \small
  \setlength{\tabcolsep}{2.4pt}
  \resizebox{\textwidth}{!}{%
  \begin{tabular}{l|c|cc|cccccccccccccccc|c}
    \toprule
    Model & LLM & QS & SS & SC & BC & TF & MS & DD & AQ & IQ & OC & MO & HA & C & SR & S & AS & TS & OC$'$ & Total \\
    \midrule
    \rowcolor{gray!15}\multicolumn{21}{l}{\textit{Base LLM $\leq$ 1.5B}} \\
    Show-o2~\citep{showo2} & 1.5B & 82.10 & 78.31 & \textbf{97.28} & \textbf{96.78} & 97.68 & \underline{98.25} & 40.83 & \underline{65.15} & \textbf{67.06} & \underline{94.81} & 76.01 & 95.20 & 80.89 & 62.61 & \underline{57.67} & \textbf{23.29} & \textbf{25.27} & 27.00 & 81.34 \\
    TUNA~\citep{tuna} & 1.5B & \textbf{84.32} & \textbf{83.04} & \underline{95.99} & \underline{96.72} & \underline{98.02} & \textbf{98.33} & \underline{69.39} & \textbf{65.88} & \underline{66.83} & \textbf{95.41} & \textbf{92.31} & \underline{97.50} & \textbf{87.67} & \textbf{78.12} & \textbf{58.59} & \underline{23.18} & \underline{24.68} & \textbf{27.71} & \textbf{84.06} \\
    \method-Video (ours) & 1.5B & \underline{83.33} & \underline{78.74} & 92.63 & 95.98 & \textbf{99.22} & \underline{98.25} & \textbf{83.61} & 62.64 & 58.52 & 93.23 & \underline{77.23} & \textbf{98.00} & \underline{87.57} & \underline{64.56} & 52.82 & 23.11 & 24.54 & \underline{27.49} & \underline{82.41} \\
    \midrule
    \rowcolor{gray!15}\multicolumn{21}{l}{\textit{Base LLM $\geq$ 7B}} \\
    HaploOmni~\citep{haploomni} & 7B & -- & -- & \textbf{96.40} & \underline{97.60} & -- & 96.80 & \underline{65.30} & -- & -- & -- & -- & -- & -- & -- & 34.60 & -- & -- & -- & 78.10 \\
    Emu3~\citep{emu3} & 8B & -- & -- & \underline{95.32} & \textbf{97.69} & -- & \textbf{98.93} & \textbf{79.27} & \underline{59.64} & -- & \underline{86.17} & \underline{44.64} & \underline{77.71} & -- & \textbf{68.73} & \underline{37.11} & \underline{20.92} & -- & -- & \underline{80.96} \\
    PixelUMM~\citep{pixelumm} & 8B & 84.10 & 79.80 & 95.05 & 97.15 & 99.45 & \underline{98.70} & 64.44 & \textbf{61.58} & 67.63 & \textbf{95.57} & \textbf{76.75} & \textbf{97.40} & 84.26 & \underline{68.11} & \textbf{53.94} & \textbf{23.68} & 25.84 & 27.90 & \textbf{83.24} \\
    \bottomrule
  \end{tabular}}
\end{table*}

To test whether the design carries over to video, we train \method-Video with the \method-Base architecture. The VAE compresses every four frames into one latent frame, and each latent frame is encoded separately by the representation encoder. Starting from the pretrained \method-Base checkpoint, we first pretrain the model on video clips for about 80K steps and then fine-tune it on video generation and video instruction data~\citep{llavavideo,videochatflash,perceptionlm} for about 40K steps, mixing in image data throughout. We evaluate understanding on MVBench~\citep{mvbench}, LongVideoBench~\citep{longvideobench}, and LVBench~\citep{lvbench} with 49 input frames, and generation on VBench~\citep{vbench}.

Tabs.~\ref{tab:video-und} and~\ref{tab:vbench} compare \method-Video with unified models that report these benchmarks. With a 1.5B LLM, \method-Video achieves the best MVBench and LVBench scores among models of its size and is second on LongVideoBench, 0.3 behind TUNA. On VBench, it ranks second at the 1.5B scale (82.41 vs.\ 84.06 for TUNA) and achieves the highest temporal flickering, dynamic degree, and human action scores in its group.

\section{Conclusion}
\label{sec:conclusion}

We studied how understanding and generation interact in a unified multimodal model that shares both the backbone and the visual representation. Their gradients are nearly orthogonal rather than opposed; the difficulty lies instead in how the two tasks share depth, feed-forward capacity, and a VAE latent trained only for reconstruction. \method coordinates them at these three levels within one shared network through Role-Queried Attention Residuals, Role-Pooled Mixture-of-Experts, and the End-to-End Unified VAE. In controlled ablations, each component improves both understanding and generation, and their combination performs best. The resulting models achieve strong overall performance across image understanding, generation, and editing, as well as video understanding and generation.

\clearpage
\newpage
\bibliographystyle{assets/plainnat}
\bibliography{paper}

\clearpage
\newpage
\beginappendix

\paragraph{Overview.} This appendix is organized as follows. Appendix~\ref{app:gradient-analysis} details the gradient probes behind Fig.~\ref{fig:joint_motivation}: the model and probe data, how the four panels are computed, and additional statistics that support our reading of the figure. Appendix~\ref{app:implementation} gives other implementation details. Appendix~\ref{app:qualitative} shows additional text-to-image generation and image editing results.

\section{Gradient Analysis Details}
\label{app:gradient-analysis}

This section details the gradient probes behind Fig.~\ref{fig:joint_motivation}. We describe the model and the probe data (Sec.~\ref{app:probe-data}), how gradients are computed and summarized into the four panels (Sec.~\ref{app:probe-metrics}), and the controls and additional statistics that support our reading of the figure (Sec.~\ref{app:probe-plots}).

\subsection{Model and Probe Data}
\label{app:probe-data}

\paragraph{Model and checkpoints.} The probes are run on the dense 1.5B baseline used in our ablations (Sec.~\ref{sec:prelim}), which has a one-layer flow head and none of the proposed components, so the measurements reflect a standard unified model. We evaluate the raw (non-EMA) weights at five pretraining checkpoints, 1K, 5K, 10K, 30K, and 69K steps, which span early to late pretraining.

\paragraph{Probe sets.} For each task, we draw five logical batches of 200 distinct examples once and reuse them at every checkpoint. Each understanding batch contains 124 captioning examples from the image--text pretraining data and 76 text-only examples, and each generation batch contains 200 text-to-image examples from the same image--text data. The probe sets thus follow the data distributions the two tasks are actually trained on. Using logical batches rather than single examples reduces per-example noise, and using several batches per task provides a within-task reference for every statistic. The examples, image transforms, generation noise, and flow timesteps are all fixed, so differences across checkpoints reflect changes in the model rather than in the probe inputs.

\subsection{Gradient Computation and Metrics}
\label{app:probe-metrics}

\paragraph{Gradient computation.} The gradient of each logical batch is accumulated over micro-batches with the same loss normalization as in training, using BF16 forward computation and FP32 gradient accumulation. No optimizer step or gradient clipping is applied, and we verify that the model weights are unchanged after each probe. For each of the 28 layers, the attention parameters and the FFN parameters are concatenated into two separate vectors, so that every statistic can be computed per layer and per module; embeddings, normalization layers, and the task heads are excluded. We write $g_T^{(i,\ell,m)}$ for the gradient of logical batch $i$ of task $T\in\{\understand,\generate\}$ in module $m\in\{\mathrm{attn},\mathrm{FFN}\}$ of layer $\ell$.

\paragraph{Panel (a): gradient direction.} The cross-task cosine averages all $5\times5=25$ pairs of understanding and generation batches,
\begin{equation}
    c_{\understand\generate}^{\ell,m}
      = \mathbb{E}_{i,j}
        \big[\cos(g_\understand^{(i,\ell,m)},g_\generate^{(j,\ell,m)})\big],
\end{equation}
and the within-task cosine $c_{TT}^{\ell,m}$ averages the ten distinct pairs among the five batches of the same task. The within-task cosine measures how consistent the gradients of one task are across batches. It is the reference against which the cross-task cosine is read: a cross-task value near zero is meaningful only because same-task gradients are clearly aligned under the identical protocol. The panel reports the average of the two modules, $\tfrac12(c^{\ell,\mathrm{attn}}+c^{\ell,\mathrm{FFN}})$.

\paragraph{Panel (b): depth distribution of gradient energy.} From the task-mean gradient $\bar g_{T}^{\ell,m}=\mathbb{E}_i\, g_T^{(i,\ell,m)}$, we compute the gradient norm of each layer over both modules and normalize its square over layers,
\begin{equation}
    N_T^\ell=\sqrt{\norm{\bar g_T^{\ell,\mathrm{attn}}}^2+\norm{\bar g_T^{\ell,\mathrm{FFN}}}^2},
    \qquad
    e_T^\ell=\frac{(N_T^\ell)^2}{\sum_j (N_T^j)^2}.
\end{equation}
$e_T^\ell$ is the share of task $T$'s gradient energy in layer $\ell$. Because it is normalized within each task, it compares where each task learns, independently of the overall gradient scale of the two losses.

\paragraph{Panel (c): overlap of important parameters.} The importance of each parameter is estimated by its mean squared batch gradient, $F_T^{\ell,m}=\mathbb{E}_i\big[(g_T^{(i,\ell,m)})^2\big]$, a standard first-order proxy. We take the top-$p$ fraction of parameters for each task and compute their intersection-over-union,
\begin{equation}
    I_p^{\ell,m}
      = \frac{|\operatorname{Top}_p(F_\understand^{\ell,m})\cap\operatorname{Top}_p(F_\generate^{\ell,m})|}
              {|\operatorname{Top}_p(F_\understand^{\ell,m})\cup\operatorname{Top}_p(F_\generate^{\ell,m})|}.
\end{equation}
The panel uses $p=0.1$ and averages the two modules. Two independent random subsets of the same size have an expected IoU of $p/(2-p)\approx0.053$ at $p=0.1$, which is shown as the chance level.

\paragraph{Panel (d): FFN gradient ratio.} The panel shows the ratio of the task-mean FFN gradient norms of the two tasks, $R^\ell=\norm{\bar g_\understand^{\ell,\mathrm{FFN}}}/\norm{\bar g_\generate^{\ell,\mathrm{FFN}}}$, which indicates which task dominates the updates of the feed-forward capacity.

\paragraph{Aggregation and plotting.} All statistics are first computed at each checkpoint and then aggregated: each curve is the mean over checkpoints, and the shading spans the minimum and maximum over checkpoints, showing how stable each statistic is during pretraining rather than a confidence interval.

\subsection{Controls and Additional Statistics}
\label{app:probe-plots}

\paragraph{Cross-task directions.} Individual cross-task batch pairs reach a cosine of $-0.07$ in the shallowest layers and about $-0.02$ in the last layers, while their mean stays within $[-0.003, 0.017]$ at every checkpoint. The layer-averaged cross-task cosines are $-0.0016$ (attention) and $-0.0008$ (FFN) at 30K steps and $0.0022$ and $0.0029$ at 69K steps; their sign varies across checkpoints, so the data do not indicate a consistent opposition. Within-task cosines remain clearly positive; at 10K steps, the layer-averaged $\understand$--$\understand$ and $\generate$--$\generate$ cosines are $0.176$ and $0.560$ in attention and $0.145$ and $0.462$ in FFNs.

\paragraph{Same-content control.} Because the two probe sets do not share images, we also examined pairs in which the understanding and generation examples are built from the same image--caption pairs. Cross-task gradients remain far from strongly opposed in this setting as well, with somewhat more negative cosines in the deep FFN layers. Since this control asks a different question, namely how the two tasks differ on identical visual content, it is not mixed into the batch-level curves of Fig.~\ref{fig:joint_motivation}.

\paragraph{FFN gradient ratio.} Averaged over layers, the $\understand$/$\generate$ FFN gradient ratio is about $14.4$, and 24 of the 28 layers exceed $10$; the input-adjacent layers have smaller ratios. Near the end of pretraining, the ratio is about $10$ in attention and $16$ in FFNs, so the imbalance persists throughout pretraining.

\section{Other Implementation Details}
\label{app:implementation}

Following Show-o2~\citep{showo2} and TUNA~\citep{tuna}, the flow head is a stack of Transformer layers with adaLN-Zero timestep modulation, using 10 layers in Show-o2 and 16 layers in TUNA-7B. \method-Base uses 10 layers and \method-Pro uses 8 layers. In \method-Pro, understanding tokens pass through the native projector of Qwen3.5, which merges $2{\times}2$ neighboring tokens, whereas generation tokens skip this merging and are projected to the LLM individually, so that each generation token corresponds to one position of the VAE latent. The ablation models (Sec.~\ref{sec:prelim}) use a one-layer flow head.

In RQ-Res, the 28 layers of \method-Base are grouped into seven blocks of four layers. A readout is performed before each of the 56 attention and FFN sublayers and once more before the output heads; each readout has its own pair of understanding and generation queries and its own RMSNorm, and the readout scores are not scaled by the hidden dimension. In the end-to-end unified VAE, the reconstruction loss uses $\lambda_1=2.0$ and $\lambda_{\mathrm{P}}=0.4$.

Both editing benchmarks are scored by GPT models. Following ImgEdit-Bench~\citep{imgedit}, we use GPT-4o (\texttt{gpt-4o-2024-11-20}) to compute its overall score. For GEdit-Bench-EN~\citep{step1xedit}, we use GPT-4.1 (\texttt{gpt-4.1-2025-04-14}) to compute the semantic consistency and perceptual quality scores, as in BAGEL~\citep{bagel}.

\section{More Qualitative Results}
\label{app:qualitative}

\subsection{Text-to-Image Generation}
\label{app:qual-t2i}

\begin{figure*}[t]
  \centering
  \includegraphics[width=\textwidth]{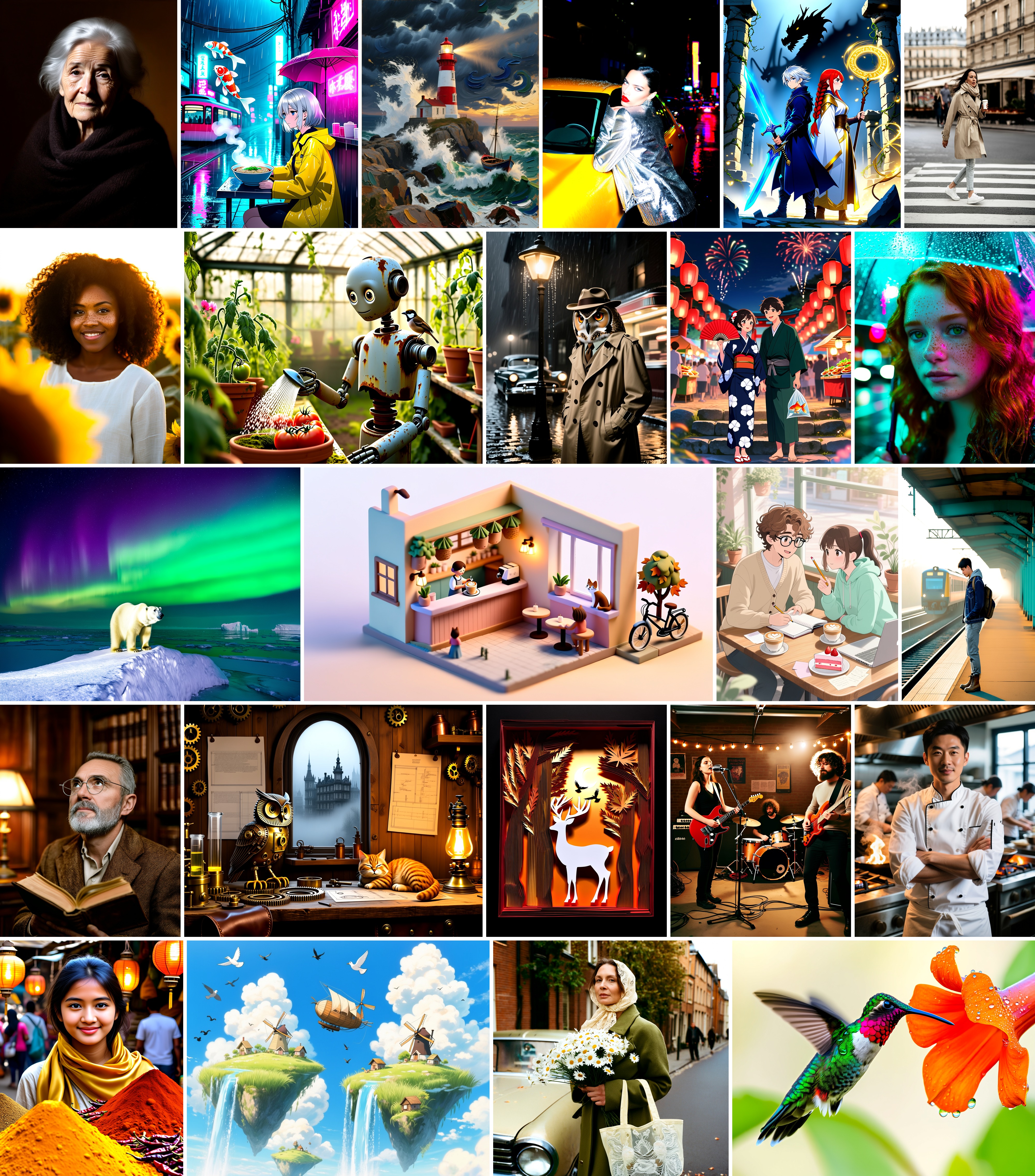}
  \caption{\textbf{Additional text-to-image samples of \method: photography, characters, and scenes.}}
  \label{fig:app-t2i-1}
\end{figure*}

\begin{figure*}[t]
  \centering
  \includegraphics[width=\textwidth]{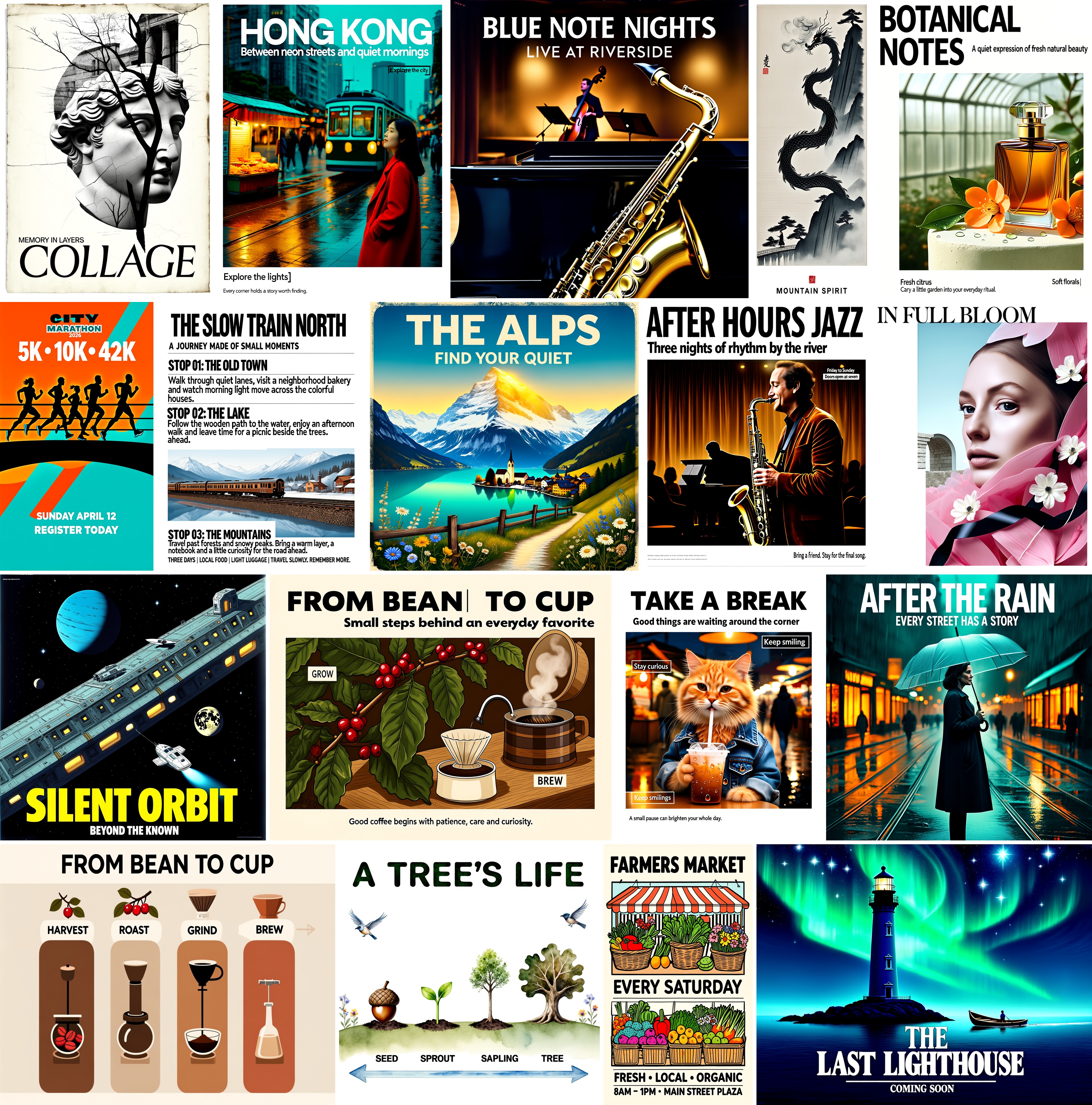}
  \caption{\textbf{Additional text-to-image samples of \method: posters, infographics, and text-rich designs.}}
  \label{fig:app-t2i-2}
\end{figure*}

Figs.~\ref{fig:app-t2i-1} and~\ref{fig:app-t2i-2} show additional text-to-image samples of \method. Fig.~\ref{fig:app-t2i-1} covers photorealistic portraits, anime and illustrated characters, and natural and fantasy scenes. Fig.~\ref{fig:app-t2i-2} covers posters, infographics, and other text-rich designs.

\subsection{Image Editing}
\label{app:qual-edit}

\begin{figure*}[t]
  \centering
  \includegraphics[width=\textwidth]{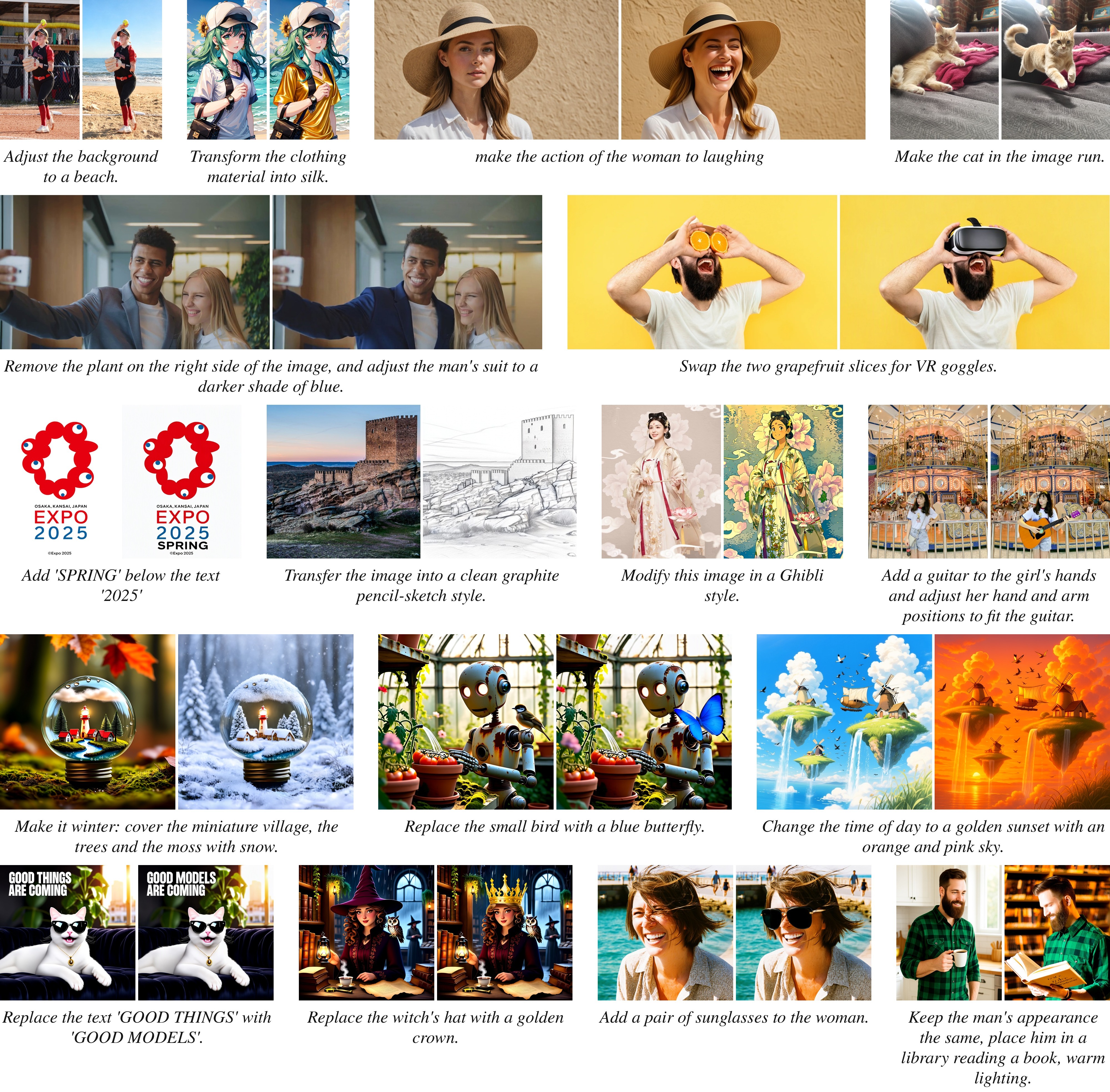}
  \caption{\textbf{Image editing examples of \method.} Each pair shows the input (left) and the edited output (right), with the instruction below. Inputs in the first three rows come from ImgEdit-Bench~\citep{imgedit} and GEdit-Bench~\citep{step1xedit}; inputs in the last two rows are generated by \method.}
  \label{fig:app-edit-single}
\end{figure*}

\begin{figure*}[t]
  \centering
  \includegraphics[width=\textwidth]{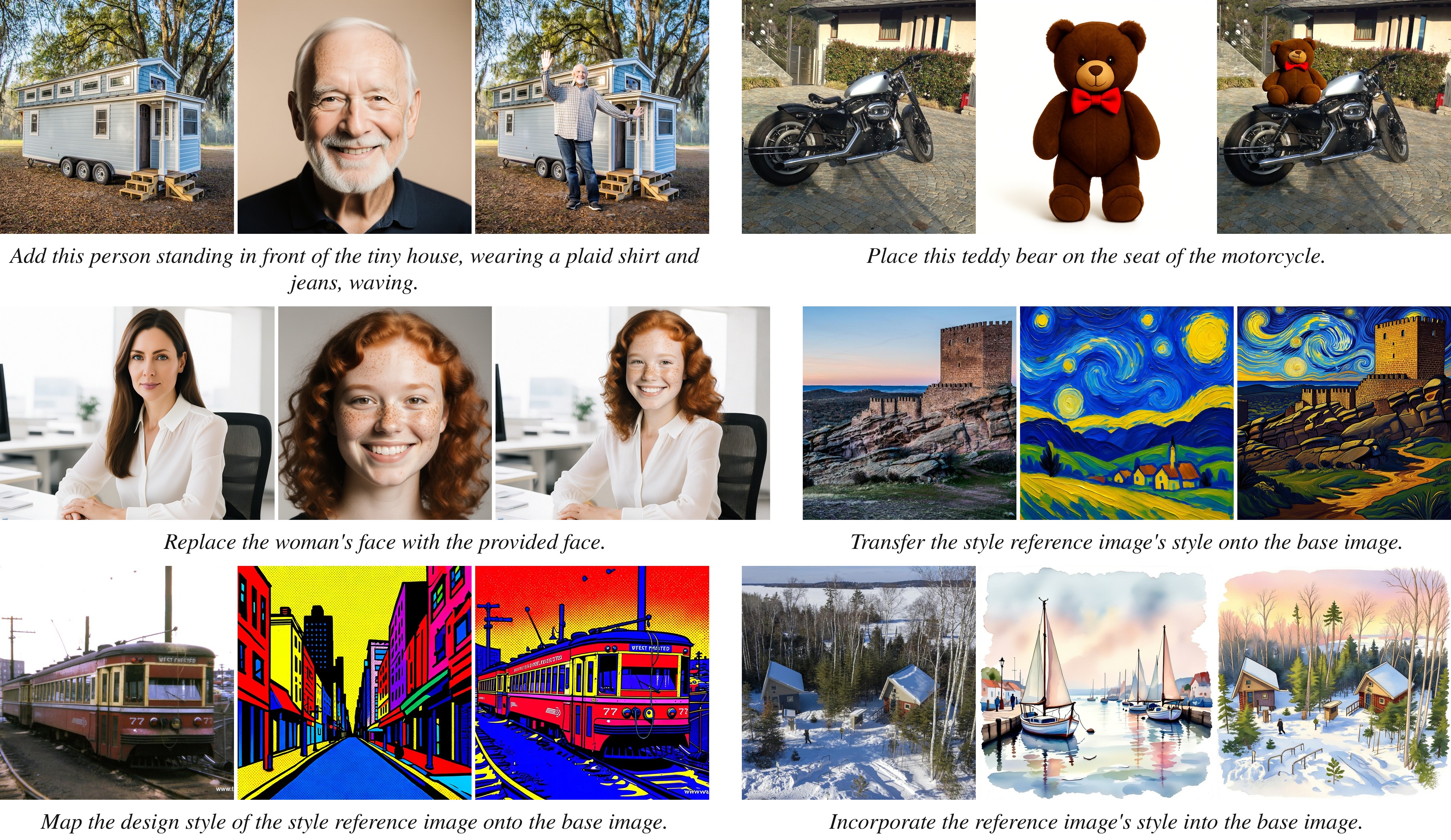}
  \caption{\textbf{Multi-reference editing examples of \method.} Each triplet shows the base image, the reference image, and the output. The examples insert a reference person or object (first row), replace a face with the reference face (second row, left), and transfer the style of the reference image (remaining examples). The reference person, face, and object are generated by \method.}
  \label{fig:app-edit-multi}
\end{figure*}

Fig.~\ref{fig:app-edit-single} shows instruction-based editing of \method, covering style, text, material, motion, and background changes as well as adding, removing, and replacing objects. The inputs include both benchmark images and images generated by \method. Fig.~\ref{fig:app-edit-multi} shows editing with an additional reference image, where \method inserts a reference person or object into a scene, replaces a face with a reference face, or transfers the style of a reference image to the base image.

\end{document}